\documentclass[10pt]{article}

\usepackage[margin=1.0in]{geometry}
\usepackage[utf8]{inputenc}
\usepackage[T1]{fontenc}
\usepackage{microtype}
\usepackage{lmodern}
\usepackage{setspace}
\usepackage{amsmath,amssymb,amsthm,mathtools,bm}
\usepackage{mathrsfs}

\usepackage{graphicx}
\usepackage{booktabs}
\usepackage{array}
\usepackage{caption}
\usepackage{enumitem}

\usepackage[dvipsnames]{xcolor}
\definecolor{eqtint}{RGB}{63,98,152}
\usepackage{tcolorbox}
\tcbuselibrary{skins,breakable}
\newtcolorbox{eqbox}{
  colback=eqtint!5!white,
  colframe=gray!25,
  boxrule=0pt,
  arc=2pt,
  left=6pt,right=6pt,
  top=4pt,bottom=4pt,
  boxsep=0pt,
  enhanced,
  breakable
}

\graphicspath{{figures/}{./}}

\newsavebox{\tblfitbox}
\newcommand{\fitlinewidth}[1]{%
  \sbox{\tblfitbox}{#1}%
  \ifdim\wd\tblfitbox>\linewidth
    \resizebox{\linewidth}{!}{\usebox{\tblfitbox}}%
  \else
    \usebox{\tblfitbox}%
  \fi
}

\usepackage[numbers,sort&compress]{natbib}
\usepackage[colorlinks=true,linkcolor=NavyBlue,citecolor=NavyBlue,urlcolor=NavyBlue]{hyperref}
\usepackage[capitalize,noabbrev]{cleveref}

\theoremstyle{plain}
\newtheorem{theorem}{Theorem}[section]
\newtheorem{proposition}[theorem]{Proposition}
\newtheorem{corollary}[theorem]{Corollary}
\theoremstyle{remark}
\newtheorem{remark}[theorem]{Remark}

\newcommand{\R}{\mathbb{R}}
\newcommand{\Z}{\mathbb{Z}}
\newcommand{\C}{\mathbb{C}}
\newcommand{\Sp}{\mathrm{Sp}}
\newcommand{\SL}{\mathrm{SL}}
\newcommand{\SO}{\mathrm{SO}}
\newcommand{\GL}{\mathrm{GL}}
\newcommand{\spalg}{\mathfrak{sp}}

\newcommand{\sinc}{\operatorname{sinc}}
\newcommand{\softplus}{\operatorname{softplus}}
\newcommand{\sgn}{\operatorname{sgn}}
\newcommand{\tr}{\operatorname{tr}}
\newcommand{\diag}{\operatorname{diag}}
\newcommand{\bH}{\mathbf{H}}
\newcommand{\bS}{\mathbf{S}}
\newcommand{\bJ}{\mathbf{J}}
\newcommand{\bK}{\mathbf{K}}
\newcommand{\bI}{\mathbf{I}}
\newcommand{\bR}{\mathbf{R}}
\newcommand{\bD}{\mathbf{D}}
\newcommand{\bOm}{\mathbf{\Omega}}
\newcommand{\bq}{\mathbf{q}}
\newcommand{\bk}{\mathbf{k}}
\newcommand{\bv}{\mathbf{v}}
\newcommand{\bx}{\mathbf{x}}
\newcommand{\bu}{\mathbf{u}}
\newcommand{\bw}{\mathbf{w}}
\newcommand{\bxi}{\bm{\xi}}
\newcommand{\betaa}{\bm{\eta}}
\newcommand{\IwaPE}{\textsc{IwaPE}}

\title{\textbf{\IwaPE{}: Symplectic Positional Encoding via the \\ Iwasawa Decomposition}}

\author{
  Zhongping Ji \\
  \small  \\
  \small jzp@hdu.edu.cn
}
\date{}

\begin{document}
\maketitle

\begin{abstract}
Rotary positional embeddings (RoPE) encode relative positions through rotations, while additive methods such as ALiBi and FoX explicitly control how attention decays with distance.
Can we unify both mechanisms through a single transformation on the original head space, without extra dimensions or explicit bias matrices? 
We introduce \textbf{\IwaPE{}}, a positional encoding method based on the Iwasawa decomposition of the symplectic group $\Sp(2,\R)$.
\IwaPE{} uses rotations to encode relative positions and shears to produce content-dependent distance penalties.
Its contextual variant, \textbf{\IwaPE{}-Ctx}, further allows the model to adjust the effective distance between tokens based on the intervening context. 
We show that intermediate elliptic transformations reduce to rotations under unconstrained linear projections, while even small deviations from a pure shear can reverse the distance penalty at long contexts.
Together, these results motivate a simple design that assigns each two-dimensional block to either a rotation or a shear.
We also develop a fused Triton attention kernel that avoids numerical cancellation in BF16 without materializing quadratic bias matrices. 
On $124\text{M}$-parameter models trained on $1\text{B}$ FineWeb-Edu tokens, \IwaPE{} and \IwaPE{}-Ctx outperform RoPE, FoX, and GRAPE-AP in validation perplexity and average zero-shot accuracy.
When extending the context from $2\text{K}$ to $16\text{K}$, \IwaPE{}-Ctx improves from $26.37$ to $24.94$ perplexity, while RoPE degrades from $28.10$ to $36.66$ and explicit-bias GRAPE-AP runs out of memory on a $24\text{ GB}$ GPU.
During training, \IwaPE{} runs nearly twice as fast as GRAPE-AP with $46.9\%$ less peak memory.
\end{abstract}

\section{Introduction}
\label{sec:intro}

Self-attention~\citep{vaswani2017attention} is permutation-equivariant, so autoregressive Transformers rely on positional encoding for two complementary functions: relative-phase alignment within the training window, and controlled distance attenuation when evaluation lengths exceed training.
Current positional encodings typically separate these roles across distinct mechanisms.
Orthogonal rotary methods, starting with RoPE~\citep{su2024roformer} and extended in LieRE~\citep{ostmeier2025liere}, STRING~\citep{schenck2025string}, and GRAPE-M~\citep{zhang2026grape}, act inside compact $\SO(d)$ with zero KV-cache overhead and full FlashAttention-2 compatibility~\citep{dao2024flashattention2}, but periodic rotations provide no monotonic distance decay and often degrade past $L_{\text{train}}$.
Additive distance and forgetting biases, including ALiBi~\citep{press2022train}, FoX~\citep{lin2025forgetting}, and path-integral GRAPE-AP~\citep{zhang2026grape}, stabilize length extrapolation through causal logit penalties, yet they sit outside $\SO(d)$ and in path-integral form require extra KV-cache probes and explicit $L\times L$ bias matrices.
Exponential coordinate scaling methods such as xPos~\citep{sun2023xpos}, HoPE~\citep{dai2025hope}, and damped hyperbolic shears~\citep{ji2026hyspe} maintain boundedness by leaving volume-preserving groups via external scalar damping.

The algebraic barrier sits in the Euclidean inner product $\bq^\top \bI \bk$.
Rotations obey $\bR_m^\top \bR_n = \bR_{n-m}$ so absolute positions cancel, whereas applying a unipotent shear $\bS_m = \begin{bsmallmatrix}1 & 0 \\ cm & 1\end{bsmallmatrix}$ symmetrically to queries and keys leaves a non-relative cross-term $c^2 mn\, q_{m,1}k_{n,1}$.
Prior Lie-group frameworks therefore keep rotations in $\SO(d)$ and move additive biases into a separate lifted space $\GL(d+k)$~\citep{zhang2026grape}.

In this work, we construct positional actions from the real symplectic group $\Sp(2,\R)^{d/2} = \SL(2,\R)^{d/2}$ acting directly on $\R^d$.
The Iwasawa decomposition $\Sp(2,\R) = KAN$~\citep{hall2015lie} decomposes $\spalg(2,\R)$ into rotary ($\mathfrak{k}$), hyperbolic ($\mathfrak{a}$), and unipotent shear ($\mathfrak{n}$) directions.
Every $\bS \in \Sp(2,\R)$ preserves the canonical skew form $\bOm = \begin{bsmallmatrix}0 & 1 \\ -1 & 0\end{bsmallmatrix}$ ($\bS^\top\bOm\bS = \bOm$), which cancels the non-relative $mn$ cross-term and intertwines symplectic and Euclidean scoring via $\bOm\bS_n^{-1} = \bS_n^\top\bOm$:
\begin{eqbox}
\begin{equation}
  \omega(\bS_m^{-1}\bq_m, \bS_n^{-1}\bk_n)
  = \bq_m^\top (\bOm \bS_{m-n}) \bk_n
  \quad \Longleftrightarrow \quad
  (\bS_m^{-1}\bq_m)^\top (\bS_n^\top \bk_n) = \bq_m^\top \bS_{n-m}^\top \bk_n.
  \label{eq:intro-cancel}
\end{equation}
\end{eqbox}
On $\R^d$, compact rotations $K$ recover standard RoPE, while nilpotent generators in $N$ yield a linear distance term with rank-$1$ orthogonal bilinear gating inside the existing query and key coordinates.
Requiring both volume preservation ($\det = 1$) and zero Lyapunov exponents rules out the hyperbolic exterior ($\Delta < 0$).

Our main contributions are:
\begin{enumerate}[leftmargin=1.5em,itemsep=2pt]
  \item \textbf{Iwasawa $\Sp(2,\R)$ framework and nilpotent bilinear gating (\cref{sec:method}).}
  We organize rotary ($K$), hyperbolic ($A$), and unipotent ($N$) actions in $\spalg(2,\R)$ (\cref{tab:iwasawa}), derive a singularity-free contragredient scoring law on the closed light cone $\Delta \ge 0$ (\cref{thm:unified}), and show that any nonzero $2\times 2$ nilpotent generator yields Euclidean content similarity coupled with rank-$1$ orthogonal bilinear distance gating on the same coordinates (\cref{cor:nilpotent}).
  We also prove \emph{Conjugacy Collapse} (\cref{prop:conjugacy}): under unconstrained static linear projections, elliptic interior blocks ($\Delta > 0$) span the same function class as learnable RoPE.

  \item \textbf{Elliptic Bounce and two-phase $K \cup N$ design (\cref{sec:elliptic-bounce,sec:sign-safe}).}
  For a near-parabolic elliptic block ($\rho = 1 - \varepsilon$), the shear coefficient is approximately linear at short offsets. It reaches its minimum at $L^*/2$, changes sign at $L^* = \pi / (\theta\sqrt{1-\rho^2})$, and attains a positive peak of magnitude $r=\Theta(\varepsilon^{-1/2})$ at $3L^*/2$ (\cref{thm:bounce}).
  Guided by Conjugacy Collapse and Elliptic Bounce, we assign each head to locked rotary ($K$) and unipotent ($N$) blocks with non-negative softplus gating and optional input-dependent proper time (\IwaPE{}-Ctx).

  \item \textbf{Tile-relative BF16 Triton FlashAttention-2 kernel (\cref{sec:numerical}).}
  Unipotent shears have condition number $\kappa_2(\bS_m) = \Theta((2\theta m)^2)$, making global BF16 shearing susceptible to severe numerical cancellation.
  Exploiting the group homomorphism inside FlashAttention-2 SRAM tiles (\cref{prop:tile-reset}), we implement a fused Triton~\citep{tillet2019triton} kernel that lowers $8\text{K}$ BF16 RMSE by $286\times$ while keeping peak VRAM flat across a $32\times$ sequence-length sweep.

  \item \textbf{Empirical evaluation (\cref{sec:experiments}).}
  In $124\text{M}$ FineWeb-Edu pretraining ($1.0\text{B}$ tokens, $L_{\text{train}} = 2{,}048$, BF16), \IwaPE{}-Ctx and \IwaPE{} outperform RoPE, FoX, and official GRAPE-AP in validation loss, monotonic $8\times$ extrapolation ($16\text{K}$), and average zero-shot accuracy across seven benchmarks, while training nearly $2\times$ faster than GRAPE-AP with $46.9\%$ less peak VRAM.
\end{enumerate}

\section{Related Work}
\label{sec:related}

\paragraph{Rotary, additive, and lifted Lie-group encodings.}
RoPE~\citep{su2024roformer} applies commuting $2\times 2$ rotations in $\SO(d)$, motivating context-extension methods such as YaRN~\citep{peng2024yarn}, mechanistic analyses~\citep{barbero2025round}, and Lie-group generalizations including LieRE~\citep{ostmeier2025liere}, STRING~\citep{schenck2025string}, and GRAPE-M~\citep{zhang2026grape}.
All remain inside compact $\SO(d)$ and provide no monotonic distance decay.
To stabilize length extrapolation, relative biases~\citep{shaw2018self,dai2019transformerxl}, ALiBi~\citep{press2022train}, and KERPLE~\citep{chi2022kerple} add static distance penalties, while FoX~\citep{lin2025forgetting}, CoPE~\citep{golovneva2024cope}, DAPE~\citep{zheng2024dape}, algebraic encodings~\citep{kogkalidis2024algebraic}, and PaTH Attention~\citep{yang2025path} introduce input-dependent decay or position updates.
GRAPE~\citep{zhang2026grape} interprets ALiBi and FoX as unipotent actions in a lifted space $\GL(d+k)$ (GRAPE-A and path-integral GRAPE-AP), placing rotations and unipotent biases in separate groups and adding per-head KV-cache probes plus explicit $L\times L$ bias matrices.
\IwaPE{} places both actions inside $\Sp(2,\R)^{d/2}$ on $\R^d$ with a tiled FlashAttention-2 kernel.

\paragraph{Hyperbolic and concurrent symplectic encodings.}
Multiplicative contraction schemes such as xPos~\citep{sun2023xpos} and HoPE~\citep{dai2025hope} apply exponential damping to bound distant keys, while StretchTime~\citep{kim2026stretchtime} uses symplectic attention for time-series trajectories.
Closest to our setting is the concurrent preprint HySPE~\citep{ji2026hyspe}, which studies the hyperbolic branch ($A$) of $\Sp(2,\R)$ via symmetric dual shears and multiplies an external scalar damping factor $e^{-\gamma(m-n)}$ to suppress the reciprocal growing mode, yielding a dissipative conformal contraction ($\det = e^{-2\gamma(m-n)} \to 0$) in $\R_+ \times \Sp(2,\R)$.
\IwaPE{} stays inside volume-preserving ($\det = 1$) $\Sp(2,\R)$ on the zero-Lyapunov $K \cup N$ sector, supports bilateral content gating and contextual proper time, and provides a fused Triton FlashAttention-2 kernel.

\section{Iwasawa Positional Encoding on $\Sp(2,\R)$}
\label{sec:method}

\subsection{Iwasawa Algebra Decomposition and the Causal Light Cone}
\label{sec:prelim}

Partition an attention head of even dimension $d = 2K$ into $K$ two-dimensional blocks $\R^d = \bigoplus_{k=1}^{K} \R^2$.
On each block, let $\omega(\bu, \bv) = \bu^\top \bOm \bv = u_1 v_2 - u_2 v_1$ denote the canonical symplectic form with $\bOm = \begin{bsmallmatrix} 0 & 1 \\ -1 & 0 \end{bsmallmatrix}$.
The real symplectic group $\Sp(2,\R) = \{\bS \in \R^{2\times 2} : \bS^\top \bOm \bS = \bOm\}$ coincides with $\SL(2,\R)$ ($\det = 1$).
By the Iwasawa decomposition~\citep{hall2015lie}, $\Sp(2,\R) = KAN$, and its Lie algebra $\spalg(2,\R)$ of traceless $2\times 2$ real matrices splits as a vector-space direct sum
\begin{eqbox}
\begin{equation}
  \spalg(2,\R) = \underbrace{\mathfrak{k}}_{\R\bJ\text{ (rotary)}} \;\oplus\;
                 \underbrace{\mathfrak{a}}_{\R\bK_1\text{ (hyperbolic)}} \;\oplus\;
                 \underbrace{\mathfrak{n}}_{\R\mathbf{E}\text{ (unipotent shear)}},
  \label{eq:iwasawa-alg}
\end{equation}
\end{eqbox}
with basis generators $\bJ = \begin{bsmallmatrix} 0 & -1 \\ 1 & 0 \end{bsmallmatrix}$, $\bK_1 = \begin{bsmallmatrix} 1 & 0 \\ 0 & -1 \end{bsmallmatrix}$, and $\mathbf{E} = \begin{bsmallmatrix} 0 & 0 \\ 1 & 0 \end{bsmallmatrix}$ ($\mathbf{E}^2 = \mathbf{0}$).
Every generator $\bH \in \spalg(2,\R)$ takes the form
\begin{eqbox}
\begin{equation}
  \bH(\lambda_K, \lambda_A, \lambda_N)
  = \lambda_K \bJ + \lambda_A \bK_1 + \lambda_N \mathbf{E}
  = \begin{bmatrix} \lambda_A & -\lambda_K \\ \lambda_K + \lambda_N & -\lambda_A \end{bmatrix}
  =: \begin{bmatrix} a & -b \\ c & -a \end{bmatrix},
  \label{eq:generator}
\end{equation}
\end{eqbox}
where $a = \lambda_A$, $b = \lambda_K$, and $c = \lambda_K + \lambda_N$.

\paragraph{Non-commutativity and the one-parameter subgroup.}
The three Iwasawa basis generators do not commute: $[\bJ, \mathbf{E}] = -\bK_1$, $[\bK_1, \mathbf{E}] = -2\mathbf{E}$, and $[\bJ, \bK_1] = -2\bJ + 4\mathbf{E}$.
Multiplying separate subgroup exponentials $e^{m\lambda_K \bJ} e^{m\lambda_A \bK_1} e^{m\lambda_N \mathbf{E}}$ therefore breaks the relative law $\bS_m \bS_n^{-1} = \bS_{m-n}$ in general.
We instead combine the basis at the Lie-algebra level into a fixed generator $\bH$ and define the one-parameter subgroup $\bS_m := \exp(m\bH)$, which satisfies $\bS_m \bS_n^{-1} = \bS_{m-n}$ identically because $[m\bH, n\bH] = \mathbf{0}$.
Here, the Iwasawa basis organizes the $3$-dimensional generator space, the one-parameter subgroup guarantees exact relative-position equivariance, and the symplectic structure supplies volume preservation ($\det = 1$) together with the intertwiner $\bOm\bS_n^{-1} = \bS_n^\top\bOm$.

\begin{figure}[t]
  \centering
  \includegraphics[width=\textwidth]{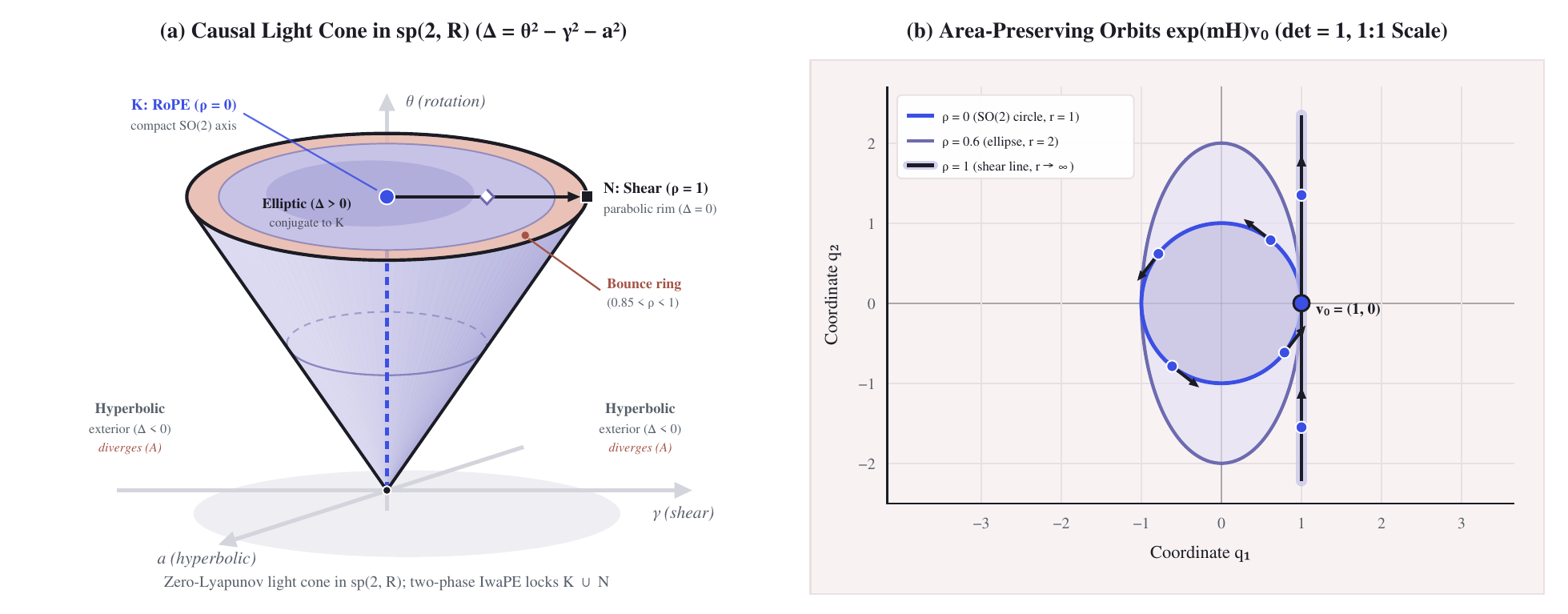}
  \caption{\textbf{Geometry of \IwaPE{} on $\spalg(2,\R)$.}
  \textbf{(a)} The $(2+1)$D Lorentzian light cone $\Delta = \theta^2 - \gamma^2 - a^2 = 0$. Inside ($\Delta > 0$) lie elliptic orbits conjugate to the central rotary axis $K = \SO(2)$ ($\rho = 0$); on the parabolic boundary ($\Delta = 0$, $\rho = 1$) lie nilpotent generators yielding unipotent shears $N$; outside ($\Delta < 0$) lie exponentially diverging hyperbolic flows. The outer ring ($0.85 < \rho < 1$) marks the Elliptic Bounce zone (\cref{thm:bounce}).
  \textbf{(b)} Area-preserving ($\det = 1$) phase-space orbits $\exp(m\bH)\bv_0$ plotted at equal $1{:}1$ coordinate scale, deforming from an $\SO(2)$ unit circle ($\rho = 0$) through symplectic ellipses ($0 < \rho < 1$) to a unipotent shear line ($\rho = 1$).}
  \label{fig:lightcone}
\end{figure}

Writing $\theta := \frac{b+c}{2}$ and $\gamma := \frac{c-b}{2}$, the determinant defines the $(2+1)$D Lorentzian invariant on $\spalg(2,\R)$:
\begin{eqbox}
\begin{equation}
  \Delta := \det(\bH) = bc - a^2 = \theta^2 - \gamma^2 - a^2.
  \label{eq:lorentz}
\end{equation}
\end{eqbox}
Since $\tr(\bH) = 0$, the Cayley-Hamilton theorem gives $\bH^2 = -\Delta\,\bI_2$, dividing $\spalg(2,\R)\setminus\{\mathbf{0}\}$ into \emph{elliptic} ($\Delta > 0$), \emph{parabolic} ($\Delta = 0$, nilpotent $\bH^2 = \mathbf{0}$), and \emph{hyperbolic} ($\Delta < 0$) regimes (\cref{tab:iwasawa,fig:lightcone}a).

\begin{table}[t]
\centering
\caption{\textbf{Iwasawa taxonomy of $2\times 2$ positional actions in $\Sp(2,\R) = KAN$.} Requiring both volume preservation ($\det = 1$) and zero Lyapunov exponents rules out the hyperbolic regime ($\Delta < 0$). \IwaPE{} operates on the zero-Lyapunov $K \cup N$ sector.}
\label{tab:iwasawa}
\footnotesize
\setlength{\tabcolsep}{3.8pt}
\fitlinewidth{%
\begin{tabular}{@{}lccccc@{}}
\toprule
\textbf{Iwasawa Factor} & \textbf{Generator} & \textbf{Action $\exp(m\,\cdot)$} & \textbf{Lyapunov Exp.} & \textbf{Positional Family} & \textbf{Role in \IwaPE{}} \\
\midrule
Compact $K$ ($\mathfrak{k}$) & $\bJ = \begin{bsmallmatrix}0 & -1 \\ 1 & 0\end{bsmallmatrix}$ & Rotation $\SO(2)$ & $0$ & RoPE, GRAPE-M & Locked $K$ phase ($\rho = 0$) \\
Unipotent $N$ ($\mathfrak{n}$) & $\mathbf{E} = \begin{bsmallmatrix}0 & 0 \\ 1 & 0\end{bsmallmatrix}$ & Shear $\begin{bsmallmatrix}1 & 0 \\ m\lambda_N & 1\end{bsmallmatrix}$ & $0$ & ALiBi, FoX, GRAPE-A & Locked $N$ phase ($\rho = 1$) \\
Abelian $A$ ($\mathfrak{a}$) & $\bK_1 = \begin{bsmallmatrix}1 & 0 \\ 0 & -1\end{bsmallmatrix}$ & $\diag(e^{m\lambda_A}, e^{-m\lambda_A})$ & $\pm|\lambda_A| \ne 0$ & xPos, HoPE, HySPE (damped) & Excluded ($\Delta < 0$ diverges) \\
\bottomrule
\end{tabular}%
}
\end{table}

\paragraph{Why volume preservation with zero Lyapunov exponents rules out $\Delta < 0$.}
A standalone hyperbolic flow $\bS_m = \exp(m\lambda_A \bK_1) = \diag(e^{m\lambda_A}, e^{-m\lambda_A}) \in A$ preserves $\det = 1$, yet under contragredient scoring (\cref{thm:unified}) produces
\begin{eqbox}
\begin{equation}
  \tilde{\bq}_m^\top \tilde{\bk}_n = e^{-\lambda_A(m-n)}\,q_{m,1}k_{n,1} + e^{+\lambda_A(m-n)}\,q_{m,2}k_{n,2}.
  \label{eq:hyperbolic-blowup}
\end{equation}
\end{eqbox}
Exponential decay on one coordinate forces reciprocal exponential growth $e^{+|\lambda_A|(m-n)}$ on its partner, violating zero Lyapunov exponents.
Suppressing this growth requires external scalar damping $e^{-\gamma(m-n)}$, which leaves $\Sp(2,\R)$ for $\R_+ \times \Sp(2,\R)$ ($\det \to 0$).
Restricting instead to the positive cone $\mathfrak{k}_+ \oplus \mathfrak{n}_+$ ($a = 0$, $\lambda_K, \lambda_N \ge 0$) maintains $\Delta = \theta^2(1 - \rho^2) \ge 0$ with $\rho = \gamma/\theta \in [0, 1]$, $\det = 1$, and zero Lyapunov exponents everywhere.

\begin{remark}[Full circular light cone]
\label{rem:full-cone}
The condition $\Delta \ge 0$ does not prohibit a nonzero $\mathfrak{a}$-component: setting $a = \rho\theta\sin\phi$ and $\gamma = \rho\theta\cos\phi$ ($\rho \in [0,1]$) preserves $\Delta = \theta^2(1-\rho^2) \ge 0$ and zero Lyapunov exponents, rotating the shear axis within each $2\times 2$ plane.
Because $\phi$ is absorbed by unconstrained linear projections $W_Q, W_K$, we default to the canonical gauge $\phi = 0$ ($a = 0$).
\end{remark}

\subsection{Unified Closed-Form Action and Nilpotent Bilinear Structure}
\label{sec:unified}

Define the two entire functions $f_0(x) := \sum_{n=0}^{\infty} \frac{(-1)^n x^n}{(2n)!} = \cos(\sqrt{x})$ and $f_1(x) := \sum_{n=0}^{\infty} \frac{(-1)^n x^n}{(2n+1)!} = \sinc(\sqrt{x})$, with $f_0(0) = f_1(0) = 1$.

\begin{theorem}[Unified $\Sp(2,\R)$ Positional Action and Contragredient Scoring]
\label{thm:unified}
Let $\bH = \begin{bsmallmatrix} a & -b \\ c & -a \end{bsmallmatrix} \in \spalg(2,\R)$ satisfy $\Delta = bc - a^2 \ge 0$, and let $\bS_m := \exp(m\bH)$. Then for all $m, n \in \R$:
\begin{enumerate}[leftmargin=1.5em,itemsep=1pt]
  \item \textbf{Closed Form:} $\bS_m = f_0(m^2\Delta)\,\bI_2 + m\,f_1(m^2\Delta)\,\bH$ and $\bS_m^{-1} = \bS_{-m}$.
  \item \textbf{Symplectic and Contragredient Euclidean Equivalence:} Using $\bS^\top\bOm\bS = \bOm \iff \bOm\bS_n^{-1} = \bS_n^\top\bOm$, defining $\tilde{\bq}_m := \bS_m^{-1}\bq_m$ and $\tilde{\bk}_n := \bS_n^\top \bk_n$ yields an exact relative-position Euclidean score with $\Delta_{mn} := m - n$:
  \begin{eqbox}
  \begin{equation}
    s^{(2)}_{m,n} := \tilde{\bq}_m^\top \tilde{\bk}_n = \bq_m^\top \bS_{n-m}^\top \bk_n
    = f_0(\Delta_{mn}^2 \Delta)\,(\bq_m^\top \bk_n)
      + \Delta_{mn}\,f_1(\Delta_{mn}^2 \Delta)\,\bq_m^\top (-\bH^\top) \bk_n.
    \label{eq:form2}
  \end{equation}
  \end{eqbox}
  In the $a = 0$ gauge ($b = (1-\rho)\theta$, $c = (1+\rho)\theta$, $\omega_0 = \sqrt{\Delta}$),
  \begin{eqbox}
  \begin{equation}
    s^{(2)}_{m,n} = \cos(\Delta_{mn}\omega_0)\,(q_{m,1}k_{n,1} + q_{m,2}k_{n,2})
      + \Delta_{mn}\sinc(\Delta_{mn}\omega_0)\,\big[-c\,q_{m,1}k_{n,2} + b\,q_{m,2}k_{n,1}\big].
    \label{eq:form2-gauge}
  \end{equation}
  \end{eqbox}
\end{enumerate}
\end{theorem}
\begin{proof}
Since $\bH^2 = -\Delta\bI_2$, separating even and odd powers in $\exp(m\bH) = \sum_{k\ge 0}\frac{(m\bH)^k}{k!}$ yields $\bS_m = f_0(m^2\Delta)\bI_2 + m f_1(m^2\Delta)\bH$ everywhere on $\C$, with $\bS_m^{-1} = \bS_{-m}$.
Every traceless $2\times 2$ matrix obeys $\bH^\top\bOm + \bOm\bH = \mathbf{0}$, so $\bS_m^\top\bOm\bS_m = \bOm$ and $\bOm\bS_n^{-1} = \bS_n^\top\bOm$.
Then $\tilde{\bq}_m^\top\tilde{\bk}_n = \bq_m^\top(\bS_n\bS_m^{-1})^\top\bk_n = \bq_m^\top\bS_{-\Delta_{mn}}^\top\bk_n$, expanding to \eqref{eq:form2} and \eqref{eq:form2-gauge}.
\end{proof}

At zero offset ($\Delta_{mn} = 0$), \eqref{eq:form2-gauge} preserves positive-definite self-similarity $\bq_m^\top\bk_m$; at $\rho = 0$ ($b = c = \theta$), it recovers standard RoPE; and on the parabolic boundary $\rho = 1$ ($b = 0, c = 2\theta, \Delta = 0$), it simplifies to
\begin{eqbox}
\begin{equation}
  s^{(2)}_{m,n} = \underbrace{(q_{m,1}k_{n,1} + q_{m,2}k_{n,2})}_{\text{Euclidean content score}} - \underbrace{2\theta(m - n)\,q_{m,1}k_{n,2}}_{\text{bilinear distance decay}}.
  \label{eq:unipotent-bilinear}
\end{equation}
\end{eqbox}
This coupling between content similarity and orthogonal bilinear distance gating is an intrinsic property of $2\times 2$ nilpotent generators.

\begin{corollary}[Rank-1 Orthogonal Bilinear Gating from Nilpotent Generators]
\label[corollary]{cor:nilpotent}
Any nonzero nilpotent matrix $\bH \in \R^{2\times 2}$ ($\bH^2 = \mathbf{0}$, $\bH \neq \mathbf{0}$) has rank $1$ and factors as $\bH = \bxi \betaa^\top$ with nonzero orthogonal vectors $\bxi, \betaa \in \R^2$ ($\betaa^\top \bxi = 0$, hence $\bH \in \spalg(2,\R)$). Under $\bS_m = \exp(m\bH) = \bI_2 + m\bxi\betaa^\top$ and contragredient scoring \eqref{eq:form2},
\begin{eqbox}
\begin{equation}
  s^{(2)}_{m,n} = \bq_m^\top \bk_n - (m - n)\,(\betaa^\top \bq_m)(\bxi^\top \bk_n).
  \label{eq:nilpotent-general}
\end{equation}
\end{eqbox}
\end{corollary}
\begin{proof}
Since $\bH^2 = \mathbf{0}$ and $\bH \neq \mathbf{0}$, $\operatorname{rank}(\bH) = 1$, so $\bH = \bxi\betaa^\top$ with $\mathbf{0} = \bH^2 = (\betaa^\top\bxi)\bxi\betaa^\top \implies \betaa^\top\bxi = 0$.
Expanding $\bq_m^\top\bS_{n-m}^\top\bk_n = \bq_m^\top(\bI_2 - (m-n)\betaa\bxi^\top)\bk_n$ yields \eqref{eq:nilpotent-general}.
\end{proof}

Our canonical shear $\bH = \begin{bsmallmatrix}0 & 0 \\ 2\theta & 0\end{bsmallmatrix}$ corresponds to $\bxi = (0, 2\theta)^\top$ and $\betaa = (1, 0)^\top$, allowing the same two coordinates to carry both content matching and rank-$1$ orthogonal distance gating without extra probe vectors.
The non-negative softplus map introduced in \cref{sec:sign-safe} is an additional design choice that enforces causal monotonicity.

\subsection{Spectral Stability and Conjugacy Collapse}
\label{sec:spectral}

\begin{proposition}[Zero-Lyapunov Spectral Stability]
\label[proposition]{prop:spectral}
For $\bH \in \spalg(2,\R)$ and $\bS_m = \exp(m\bH)$, $\det(\bS_m) = 1$ for all $m \in \Z$.
When $\Delta \ge 0$, the spectrum is $\{e^{\pm i m\sqrt{\Delta}}\}$ ($\Delta > 0$) or $\{1, 1\}$ as a Jordan block ($\Delta = 0$), so $\lim_{|m|\to\infty}\frac{1}{|m|}\log\|\bS_m\|_2 = 0$.
Conversely, $\Delta < 0$ yields nonzero Lyapunov exponents $\pm\sqrt{|\Delta|}$.
\end{proposition}
\begin{proof}
By the Jacobi determinant identity, $\det(\bS_m) = \exp(\tr(m\bH)) = 1$.
The eigenvalues of $\bH$ satisfy $\lambda^2 + \Delta = 0$; exponentiating yields uniformly bounded norms for $\Delta > 0$, linear growth $\|\bS_m\|_2 \le 1 + |m|\|\bH\|_2$ for $\Delta = 0$, and exponential growth $e^{|m|\sqrt{|\Delta|}}$ for $\Delta < 0$.
\end{proof}

\begin{proposition}[Conjugacy Collapse of Static Elliptic Orbits]
\label[proposition]{prop:conjugacy}
For any static elliptic generator $\bH(\theta, \gamma, 0)$ with $\Delta = \theta^2 - \gamma^2 > 0$, $\omega_0 = \sqrt{\Delta}$, $r = \sqrt{(\theta+\gamma)/(\theta-\gamma)}$, and $s = \sgn(\theta)$, let $\bD_r := \diag(r^{-1/2}, r^{1/2}) \in A$. Then
\begin{eqbox}
\begin{equation}
  \bS_m = \bD_r\, \bR(s\,m\omega_0)\, \bD_r^{-1}, \qquad
  s^{(2)}_{m,n} = (\bD_r^{-1}\bq_m)^\top \bR\big(s(m-n)\omega_0\big) (\bD_r \bk_n).
\end{equation}
\end{eqbox}
Under unconstrained static linear projections $W_Q, W_K$, any elliptic block ($\Delta > 0$) spans the same function class as learnable RoPE with frequency $\omega_0$.
\end{proposition}
\begin{proof}
With $b = s\omega_0/r$ and $c = s\omega_0 r$, direct multiplication gives $\bD_r(s\omega_0\bJ)\bD_r^{-1} = \bH$.
Taking exponentials yields $\bS_m = \bD_r\bR(s\,m\omega_0)\bD_r^{-1}$, and substituting $\bS_{n-m}^\top$ into \eqref{eq:form2} proves the claim.
\end{proof}

By \cref{prop:conjugacy}, static conjugation by $A$ moves $\SO(2)$ across the open elliptic interior $\Delta > 0$, while the unipotent boundary $N$ ($\Delta = 0$) is reached only in the In\"on\"u-Wigner limit~\citep{inonu1953contraction} ($r \to \infty$, $\omega_0 \to 0$) and is not conjugate to any rotation.

\section{Extrapolation Stability, Two-Phase Design, and Tiled BF16 Execution}
\label{sec:stability}

\subsection{Elliptic Bounce and Two-Phase $K \cup N$ Locking}
\label{sec:elliptic-bounce}

Suppose a shear block sits slightly inside the light cone at $\rho = 1 - \varepsilon$ ($\varepsilon > 0$), either under a smooth bounded map $\rho = \tanh(\alpha)$ or through optimizer drift off $\rho = 1$.
For causal offsets $\Delta_{mn} = m - n \ge 0$, the dominant shear term in \eqref{eq:form2-gauge} behaves as $-c\,\Delta_{mn}\sinc(\Delta_{mn}\omega_0) = -r\sin(\Delta_{mn}\omega_0)$.

\begin{theorem}[Elliptic Bounce Instability]
\label{thm:bounce}
For any near-parabolic elliptic block with $\theta > 0$ and $\rho = 1 - \varepsilon \in (0, 1)$, let $\omega_0 = \theta\sqrt{2\varepsilon - \varepsilon^2}$ and $r = \sqrt{(2-\varepsilon)/\varepsilon}$.
Let $g(x)=-r\sin(\omega_0 x)$ denote the shear coefficient at relative offset $x\geq 0$. Its first positive zero occurs at
\begin{eqbox}
\begin{equation}
  L^*(\theta, \rho) := \frac{\pi}{\omega_0} = \frac{\pi}{\theta\sqrt{1 - \rho^2}}.
\end{equation}
\end{eqbox}
For $\omega_0 x\ll 1$, $g(x)\approx -cx$. The coefficient is negative on $(0,L^*)$, decreasing to $-r$ at $L^*/2$ and then increasing to zero at $L^*$.
It is positive on $(L^*,2L^*)$ and reaches $+r$ at $3L^*/2$.
\end{theorem}
\begin{proof}
Since $c = (2-\varepsilon)\theta$ and $\omega_0 = \theta\sqrt{\varepsilon(2-\varepsilon)}$, we have $c/\omega_0 = \sqrt{(2-\varepsilon)/\varepsilon} = r$, so $-c\,\Delta_{mn}\sinc(\Delta_{mn}\omega_0) = -r\sin(\Delta_{mn}\omega_0)$.
The short-offset approximation follows from $\sin z = z + O(z^3)$ as $z\to 0$. Since $r>0$, $g(x)$ and $\sin(\omega_0x)$ have opposite signs between consecutive zeros. The derivative $g'(x)=-c\cos(\omega_0 x)$ gives the stated extrema.
\end{proof}

\begin{figure}[t]
  \centering
  \includegraphics[width=\textwidth]{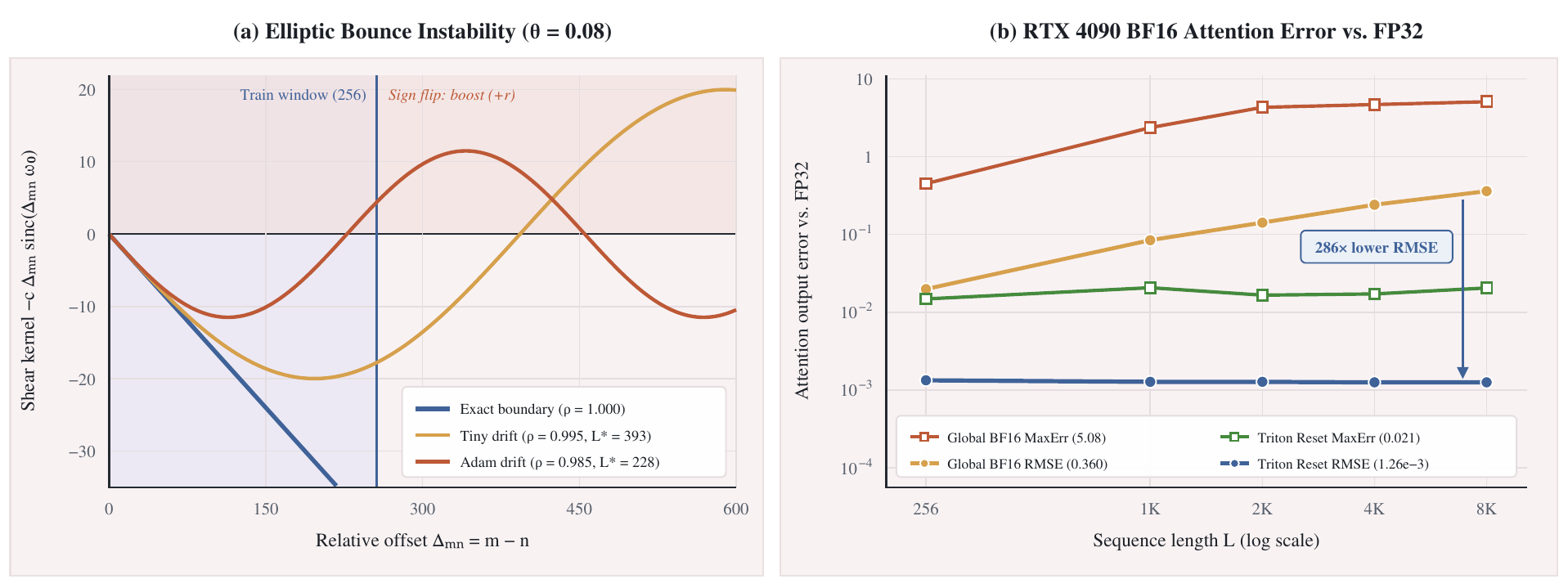}
  \caption{\textbf{Elliptic Bounce diagnosis and RTX~4090 BF16 attention accuracy.}
  \textbf{(a)} Analytical shear kernel $-c\,\Delta_{mn}\,\sinc(\Delta_{mn}\omega_0)$ ($\theta = 0.08$). For $\rho = 0.995$, the coefficient reaches its minimum at $L^*/2 \approx 197$, within the training window ($L_{\text{train}} = 256$), and changes sign at $L^* \approx 393$, beyond that window.
  \textbf{(b)} Empirical RTX~4090 BF16 attention error against FP32 across $L = 256 \to 8{,}192$ (\cref{sec:numerical}). Global BF16 shearing climbs to RMSE $0.360$ at $8\text{K}$, whereas tile-relative Triton evaluation stays flat at RMSE $1.26\times 10^{-3}$ ($286\times$ lower).}
  \label{fig:bounce-bf16}
\end{figure}

For small drift $\varepsilon \ll 1$, \cref{thm:bounce} reveals an asymptotic trade-off:
\begin{eqbox}
\begin{equation}
  L^* \approx \frac{\pi}{\theta\sqrt{2\varepsilon}}, \qquad
  r \approx \sqrt{\frac{2}{\varepsilon}}.
\end{equation}
\end{eqbox}
Smaller drift delays the sign flip beyond short training windows while enlarging the eventual positive amplification $+r$ (\cref{fig:bounce-bf16}a).
Note that $L^*$ governs the sign of the shear coefficient itself, whereas full attention logits and perplexity also depend on query and key distributions.

\paragraph{Two-phase $K \cup N$ allocation.}
Together, \cref{prop:spectral}, \cref{prop:conjugacy}, and \cref{thm:bounce} motivate removing both the diverging exterior ($\Delta < 0$) and the continuous elliptic interior ($\rho \in (0, 1)$), locking each head directly onto the two boundary subgroups $K$ and $N$:
\begin{eqbox}
\begin{equation}
  \rho_{h,k} \equiv
  \begin{cases}
    0 \;\; (\text{exact compact } K = \SO(2)), & k = 1, \dots, K_r, \\
    1 \;\; (\text{exact unipotent } N), & k = K_r + 1, \dots, K_{\mathrm{blk}},
  \end{cases}
  \label{eq:two-phase}
\end{equation}
\end{eqbox}
where $K_{\mathrm{blk}} = d/2$ and $K_c = f_{\mathrm{shear}} K_{\mathrm{blk}}$ unipotent blocks carry learnable slopes $\theta_{h,k} > 0$.
Because $\rho_{h,k}$ is fixed, boundary drift cannot occur over any horizon, and disjoint $2\times 2$ blocks commute in $\R^d$.
We use $f_{\mathrm{shear}} = 12.5\%$ ($K_c = 4$ blocks, $8$ coordinates of a $64$-dim head) for unipotent decay and $87.5\%$ ($56$ coordinates) for rotary phase, reflecting that phase alignment benefits from higher dimensionality whereas distance attenuation acts as a low-rank envelope.

\subsection{Non-Negative Softplus Gating and Contextual Proper Time}
\label{sec:sign-safe}

On the unipotent boundary ($\rho = 1, \theta > 0$), \eqref{eq:unipotent-bilinear} contributes $-2\theta(m - n) q_{m,1} k_{n,2}$.
Unrestricted signs allow pairs with $q_{m,1} k_{n,2} < 0$ to grow linearly as $+\mathcal{O}(m-n)$ and destabilize softmax.
We therefore apply $\hat{q}_{m,1} = \softplus(q_{m,1}) > 0$ and $\hat{k}_{n,2} = \softplus(k_{n,2}) > 0$ on the $K_c$ unipotent pairs, guaranteeing $-2\theta(m-n)\hat{q}_{m,1}\hat{k}_{n,2} \le 0$ for all $m \ge n$.
Because the gate is multiplicative, driving $\hat{k}_{n,2} \to 0$ lets a key persist over long spans, and driving $\hat{q}_{m,1} \to 0$ lets a query attend globally with minimal attenuation.

To support input-dependent forgetting (\textbf{\IwaPE{}-Ctx}) within the same subgroup action, each head predicts a non-negative proper-time increment from the hidden state $\bx_t$:
\begin{eqbox}
\begin{equation}
  \delta_{t,h} := \softplus(-\mathbf{w}_h^\top \bx_t - \beta_h) = -\log \sigma(\mathbf{w}_h^\top \bx_t + \beta_h) \ge 0, \qquad
  \Phi_h(m) := \sum_{\ell=1}^{m} \delta_{\ell, h}.
\end{equation}
\end{eqbox}
Rotary blocks retain integer positions $m$, while unipotent blocks advance by $\tau_h(m) = \Phi_h(m)$.
Rotary blocks follow the standard RoPE geometric schedule (base $10{,}000$), unipotent slopes $\theta_{h,k}$ match ALiBi scaling (adjusted for $1/\sqrt{d}$), and proper-time projections initialize near unit increments ($\mathbf{w}_h \sim \mathcal{N}(\mathbf{0}, 0.01^2\bI)$, $\beta_h = -\log(e-1)$).

\begin{proposition}[Exact Subgroup Law, FoX Recovery, and BF16 Streaming Cache]
\label[proposition]{prop:ctx}
Under $\bS_{h,k}(\tau(m)) = \exp(\tau(m)\bH_{h,k})$, every block obeys $\bS_{h,k}(\tau(m))\bS_{h,k}(\tau(n))^{-1} = \bS_{h,k}(\tau(m) - \tau(n))$.
At $\rho = 1$, $\tau_h(m) - \tau_h(n) = -\sum_{\ell=n+1}^m \log f_{\ell,h}$ (with $f_{\ell,h} = \sigma(\mathbf{w}_h^\top \bx_\ell + \beta_h) \in (0,1]$), recovering the exact FoX forgetting bias $D_{m,n} = \sum_{\ell=n+1}^m \log f_{\ell,h}$ whenever $\sum_{k \in N} 2\theta_{h,k}\hat{q}_{m,1}^{(k)}\hat{k}_{n,2}^{(k)} \equiv \sqrt{d}$.
For BF16 streaming decoding ($256\text{ B}$ per token per head for $K, V$ at $d_{\mathrm{head}} = 64$), static \IwaPE{} requires $1.000\times$ KV-cache, while \IwaPE{}-Ctx stores one FP32 scalar $\Phi_h(n)$ ($4\text{ B}$) per token per head ($260/256 = 1.016\times$, matching FoX and $4\times$ less extra cache than GRAPE-AP with $8$-dim BF16 probes at $1.063\times$).
\end{proposition}
\begin{proof}
Since $\tau(m)\bH_{h,k}$ and $\tau(n)\bH_{h,k}$ commute, the group law holds identically.
Dividing the summed unipotent term from \eqref{eq:unipotent-bilinear} by $\sqrt{d}$ recovers $D_{m,n}$ under the stated normalization.
The BF16 cache ratios follow directly from $2 \times 64 \times 2 = 256\text{ B}$ for $K, V$, plus $4\text{ B}$ for $\Phi_h(n)$ vs.\ $16\text{ B}$ for $8$ BF16 probes.
\end{proof}

\subsection{Equivalent Execution Forms and Fused Triton FlashAttention-2}
\label{sec:numerical}

Unlike orthogonal rotations ($\kappa_2(\bR_m) \equiv 1$), a unipotent shear has condition number $\kappa_2(\bS_m) = \Theta((2\theta m)^2)$.
Three algebraically equivalent ways exist to evaluate the same operator:
(1) \emph{global symplectic transforms} absorb positions into $Q, K$ without changing attention kernels, but make BF16 ($7$ mantissa bits) susceptible to severe numerical cancellation on nearby tokens at large $|2\theta m|$ (\cref{fig:bounce-bf16}b);
(2) \emph{explicit relative bias} avoids global conditioning loss, but materializes an $L\times L$ matrix in HBM; and
(3) \emph{fused tile-relative evaluation} exploits the group homomorphism inside FlashAttention-2 SRAM tiles to avoid both failure modes.

\begin{proposition}[Tile-Relative Decomposition]
\label[proposition]{prop:tile-reset}
For any FlashAttention query tile $m \in [m_0, m_0 + B_r)$ and key tile $n \in [n_0, n_0 + B_c)$ with local offsets $\tilde{m} = m - m_0$, $\tilde{n} = n - n_0$, and shift $D_{\mathrm{blk}} = n_0 - m_0$,
\begin{eqbox}
\begin{equation}
  \bq_m^\top \bS_{n-m}^\top \bk_n
  = \big(\bS_{\tilde{m}}^{-1}\bq_m\big)^\top
    \Big[\bS_{D_{\mathrm{blk}}}^\top \big(\bS_{\tilde{n}}^\top \bk_n\big)\Big].
  \label{eq:tile-reset}
\end{equation}
\end{eqbox}
Under two-phase locking (\cref{eq:two-phase}), writing $\bu_m := (2\bm{\theta}) \odot \hat{\bq}_{m,1} \in \R_+^{K_c}$ and $\bw_n := \hat{\bk}_{n,2} \in \R_+^{K_c}$, the pre-softmax attention logit over all $d$ channels decomposes as
\begin{eqbox}
\begin{equation}
  s_{m,n} = \frac{1}{\sqrt{d}}\Big(\underbrace{\tilde{\bq}_{m,\mathrm{rot}}^\top \tilde{\bk}_{n,\mathrm{rot}} + \hat{\bq}_{m,\mathrm{cone}}^\top \hat{\bk}_{n,\mathrm{cone}}}_{\text{bounded }\mathcal{O}(1)\text{ Tensor-Core GEMM}} \;-\; (\tau_m - \tau_n)\,\bu_m^\top \bw_n\Big).
  \label{eq:triton-score}
\end{equation}
\end{eqbox}
\end{proposition}
\begin{proof}
Writing $n - m = \tilde{n} + D_{\mathrm{blk}} - \tilde{m}$ gives $\bS_{n-m}^\top = (\bS_{\tilde{m}}^{-1})^\top \bS_{D_{\mathrm{blk}}}^\top \bS_{\tilde{n}}^\top$, proving \eqref{eq:tile-reset}.
Summing \eqref{eq:form2-gauge} over the $K_r$ rotary blocks and \eqref{eq:unipotent-bilinear} over the $K_c$ unipotent blocks gives \eqref{eq:triton-score}.
\end{proof}

\paragraph{Fused Triton FlashAttention-2 kernel and verification.}
All elementwise operations ($\cos/\sin$, $\softplus$, $2\bm{\theta}$ scaling, and $\Phi_h$ prefix sums) run outside attention in $\mathcal{O}(LHd)$ time, keeping $\mathbf{Q}, \mathbf{K}, \mathbf{V}$ well-conditioned in BF16.
Inside each $B_r \times B_c$ Triton SRAM tile, Tensor Cores compute $\mathbf{Q}_i \mathbf{K}_j^\top$ and the rank-$K_c$ ($K_c = 4$) inner product $\mathbf{U}_i \mathbf{W}_j^\top$, subtract $(\bm{\tau}_i - \bm{\tau}_j^\top) \odot (\mathbf{U}_i \mathbf{W}_j^\top)$ in FP32 registers, and feed directly into online FlashAttention-2 softmax~\citep{dao2024flashattention2} without allocating any $L\times L$ HBM buffer.
The backward pass splits into two zero-atomic-add kernels over key tiles and query tiles, preserving exact shift conservation $\sum_m d\tau_m = 0$.
On an RTX~4090, forward, backward, and chunked streaming KV-cache outputs match FP32 references across all tested shapes, and BF16 attention error stays flat from $L = 256$ to $8{,}192$ (\cref{fig:bounce-bf16}b): at $8\text{K}$, tile-relative Triton execution reduces RMSE from $0.360$ to $1.26\times 10^{-3}$ ($286\times$ lower) and MaxErr from $5.08$ to $0.021$ ($248\times$ lower).

\section{Experiments}
\label{sec:experiments}

We run all experiments on a single NVIDIA RTX~4090 ($24\text{ GB}$). Unless otherwise specified, we use BF16 mixed precision and enable \texttt{torch.compile} for all models.
Baselines follow their official configurations: RoPE~\citep{su2024roformer}, official FoX~\citep{lin2025forgetting} (zero-initialized forget bias), and official standalone GRAPE-AP ($p_{\text{head}} = 8$, \texttt{use\_rope=False})~\citep{zhang2026grape}.
All models share an identical Llama-style backbone (RMSNorm, SwiGLU, learnable QK-RMSNorm, tied embeddings) and token streams (seed~$42$).
\IwaPE{} and \IwaPE{}-Ctx use two-phase locking ($f_{\mathrm{shear}} = 12.5\%$, $K_c = 4$) with our fused Triton BF16 FlashAttention-2 kernel.

\subsection{$124\text{M}$ FineWeb-Edu Pretraining, $8\times$ Extrapolation, and Zero-Shot Benchmarks}
\label{sec:exp-fineweb}

We pretrain $124\text{M}$-parameter language models ($12$ layers, $12$ heads, $d_{\text{model}} = 768$, $d_{\text{head}} = 64$, SwiGLU $d_{\text{ff}} = 2048$, GPT-2 BPE~\citep{radford2019language} padded to $V = 50{,}304$) on $1.0\text{B}$ tokens of FineWeb-Edu~\citep{penedo2024fineweb} at $L_{\text{train}} = 2{,}048$.
Training uses $131{,}072$ tokens/step for $7{,}630$ steps with fused AdamW~\citep{loshchilov2019adamw} (cosine learning rate $10^{-3} \to 3\times 10^{-5}$, $400$-step warmup). We apply weight decay of $0.01$ to two-dimensional weights, excluding embeddings and positional parameters. Biases and normalization parameters also receive no weight decay.
We evaluate perplexity on evenly spaced samples from a held-out $10\text{M}$-token validation split at context lengths of $2\text{K}$, $4\text{K}$, $8\text{K}$, and $16\text{K}$. We also report zero-shot accuracy on seven standard multiple-choice benchmarks (\texttt{acc\_norm} on ARC-E, ARC-C, HellaSwag, OpenBookQA, PIQA; \texttt{acc} on WinoGrande and SciQ).

\begin{table}[t]
\centering
\caption{\textbf{FineWeb-Edu $124\text{M}$ pretraining ($1.0\text{B}$ tokens, $L_{\text{train}} = 2{,}048$, BF16 mixed precision, single RTX~4090).} Best in \textbf{bold}, second best \underline{underlined}. \textbf{(a)} Held-out perplexity across $1\times$ to $8\times$ ($16\text{K}$) context, training throughput, peak VRAM, and BF16 KV-cache ratio. \textbf{(b)} Zero-shot accuracy (\%) across seven benchmarks.}
\label{tab:fineweb124m}
\footnotesize
\setlength{\tabcolsep}{2.9pt}
\fitlinewidth{%
\begin{tabular}{@{}lccccccccc@{}}
\toprule
\textbf{(a) LM \& $8\times$ Extrapolation} & \textbf{Params} & \textbf{Val Loss}$\downarrow$ & \textbf{PPL@2K}$\downarrow$ & \textbf{PPL@4K}$\downarrow$ & \textbf{PPL@8K}$\downarrow$ & \textbf{PPL@16K}$\downarrow$ & \textbf{Tok/s}$\uparrow$ & \textbf{VRAM}$\downarrow$ & \textbf{KV@2K} \\
\midrule
RoPE~\citep{su2024roformer} & 123.59M & 3.3357 & 28.10 & 28.44 & 29.93 & 36.66 & \textbf{97,627} & \textbf{7.41G} & \textbf{1.000$\times$} \\
FoX~\citep{lin2025forgetting} & 123.70M & 3.3027 & 27.19 & 26.84 & 26.45 & OOM$^\dagger$ & 68,854 & 11.92G & 1.016$\times$ \\
GRAPE-AP (official, $p{=}8$) & 124.47M & 3.3006 & 27.13 & 26.87 & 26.58 & OOM & 43,957 & 15.02G & 1.063$\times$ \\
\midrule
\textbf{\IwaPE{} (Triton BF16, Ours)} & \textbf{123.59M} & \underline{3.2753} & \underline{26.45} & \underline{26.12} & \underline{25.78} & \underline{25.07} & \underline{85,147} & \underline{7.97G} & \textbf{1.000$\times$} \\
\textbf{\IwaPE{}-Ctx (Triton BF16, Ours)} & 123.70M & \textbf{3.2722} & \textbf{26.37} & \textbf{26.06} & \textbf{25.69} & \textbf{24.94} & 82,582 & 7.98G & 1.016$\times$ \\
\bottomrule
\end{tabular}%
}
\vspace{4pt}
\fitlinewidth{%
\begin{tabular}{@{}lcccccccc@{}}
\toprule
\textbf{(b) Zero-Shot Downstream (\%)} & \textbf{ARC-E} & \textbf{ARC-C} & \textbf{HellaSwag} & \textbf{OBQA} & \textbf{PIQA} & \textbf{WinoGrande} & \textbf{SciQ} & \textbf{Avg.} \\
\midrule
RoPE~\citep{su2024roformer} & 42.26 & 24.49 & 28.41 & \textbf{30.80} & \underline{60.23} & 51.14 & 71.40 & 44.10 \\
FoX~\citep{lin2025forgetting} & 43.73 & \underline{25.51} & \underline{28.94} & 28.00 & 60.01 & 49.96 & \underline{72.80} & 44.14 \\
GRAPE-AP (official, $p{=}8$) & 43.77 & 23.46 & 28.77 & 28.60 & 59.63 & \textbf{52.25} & 71.00 & 43.93 \\
\midrule
\textbf{\IwaPE{} (Ours)} & \textbf{44.74} & \textbf{26.19} & 28.91 & 28.60 & 60.17 & \underline{52.01} & 71.60 & \textbf{44.60} \\
\textbf{\IwaPE{}-Ctx (Ours)} & \underline{44.19} & 23.63 & \textbf{29.06} & \underline{29.00} & \textbf{60.61} & 51.22 & \textbf{73.20} & \underline{44.42} \\
\bottomrule
\end{tabular}%
}
\vspace{2pt}
\par
{\raggedright\scriptsize $^\dagger$Under the shared explicit-bias SDPA implementation matching the GRAPE repository; 
FoX has a standalone Triton kernel in its own repository, whereas GRAPE-AP constructs an explicit $L\times L$ path-integral bias. 
Static \IwaPE{} adds $4{,}608$ learnable $\theta_{h,k}$ scalars ($+0.004\%$).\par}
\end{table}

\begin{figure}[t]
  \centering
  \includegraphics[width=\textwidth]{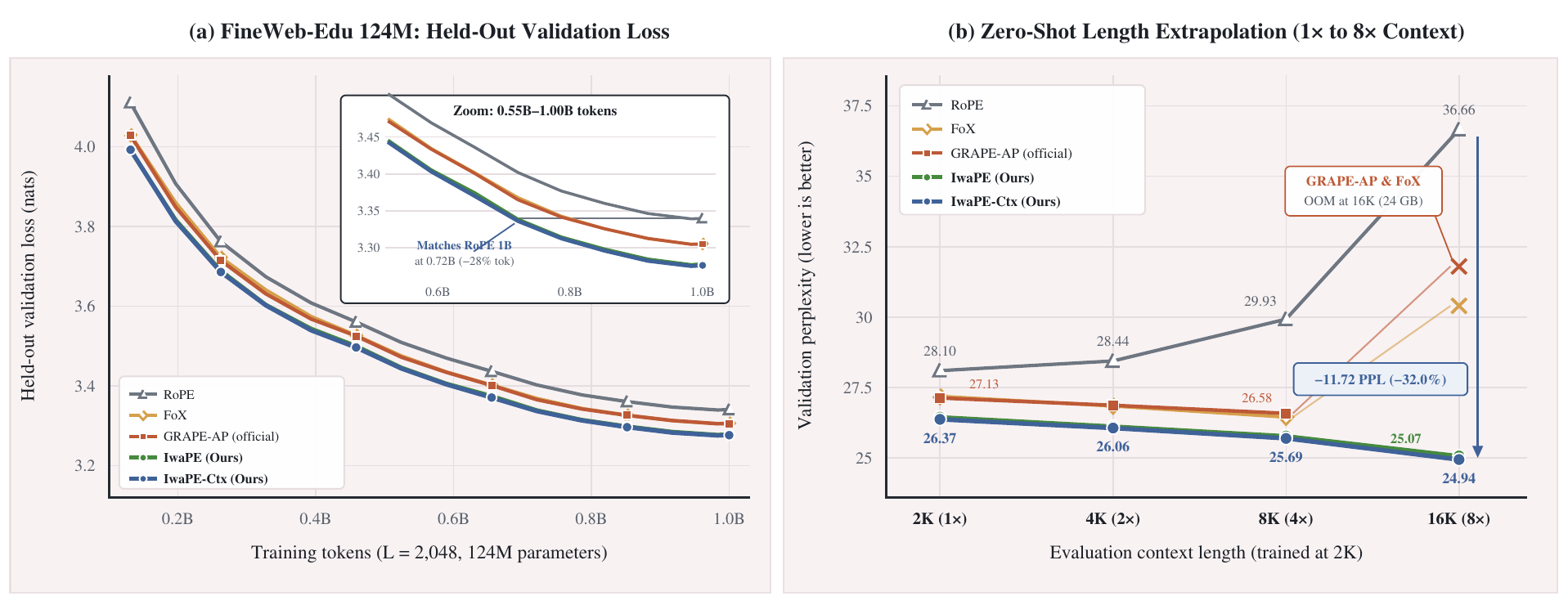}
  \caption{\textbf{FineWeb-Edu $124\text{M}$ pretraining ($1.0\text{B}$ tokens, $L_{\text{train}} = 2{,}048$, BF16 mixed precision, single RTX~4090).}
  \textbf{(a)} Held-out validation loss curves (inset zooms $0.55\text{B}$ to $1.0\text{B}$ tokens). \IwaPE{}-Ctx and \IwaPE{} stay below all baselines throughout training.
  \textbf{(b)} Zero-shot length extrapolation ($2\text{K} \to 16\text{K}$). RoPE degrades at $16\text{K}$ and explicit-bias GRAPE-AP and FoX run out of memory on $24\text{ GB}$, while \IwaPE{}-Ctx and \IwaPE{} decrease monotonically.}
  \label{fig:fineweb124m}
\end{figure}

\paragraph{Language modeling and $8\times$ extrapolation.}
Among the baselines (\cref{tab:fineweb124m}a), official GRAPE-AP and FoX improve over RoPE, reproducing the ordering observed in prior work~\citep{zhang2026grape}.
Both \IwaPE{} variants improve further at every evaluated length.
In-distribution, \IwaPE{}-Ctx reaches the lowest validation loss ($3.2722$), followed closely by static \IwaPE{} ($3.2753$), lowering perplexity by $0.76$ points relative to GRAPE-AP and $1.73$ points relative to RoPE.
Along the training curve (\cref{fig:fineweb124m}a), \IwaPE{}-Ctx matches the final $1.0\text{B}$-token loss of RoPE using $28\%$ fewer tokens ($721\text{M}$), and surpasses GRAPE-AP in $2.21\times$ less wall-clock time ($172$ vs.\ $379$ minutes).

Under zero-shot extrapolation (\cref{fig:fineweb124m}b), RoPE climbs to $36.66$ perplexity at $16\text{K}$, while explicit-bias GRAPE-AP and FoX exceed $24\text{ GB}$ VRAM.
By contrast, \IwaPE{}-Ctx and static \IwaPE{} decrease monotonically to $24.94$ and $25.07$ at $16\text{K}$ ($32.0\%$ lower than RoPE).
One plausible interpretation is that non-negative bilinear gating allows the model to suppress noisy distant tokens while preserving selective long-range context; verifying selective retrieval directly remains open (\cref{sec:limitations}).

\paragraph{Efficiency and zero-shot downstream accuracy.}
Static \IwaPE{} trains at $85.1\text{K}$ tok/s ($87.2\%$ of native C++ FlashAttention-2 RoPE), running $1.94\times$ faster than official GRAPE-AP with $46.9\%$ lower peak VRAM ($7.97\text{ GB}$ vs.\ $15.02\text{ GB}$).
\IwaPE{}-Ctx achieves nearly identical speed ($82.6\text{K}$ tok/s) and memory ($7.98\text{ GB}$).
Across the seven multiple-choice benchmarks (\cref{tab:fineweb124m}b), static \IwaPE{} ranks first ($44.60\%$) and \IwaPE{}-Ctx ranks second ($44.42\%$), winning five of the seven individual tasks.
On the four benchmarks well above chance variance at $124\text{M}$ scale (ARC-E, HellaSwag, PIQA, SciQ), \IwaPE{}-Ctx leads at $51.77\%$, ahead of GRAPE-AP ($50.79\%$) and RoPE ($50.58\%$) in the same order as validation perplexity.

\subsection{Long-Context Systems Scaling and Controlled Validation}
\label{sec:exp-systems}

\begin{figure}[t]
  \centering
  \includegraphics[width=\textwidth]{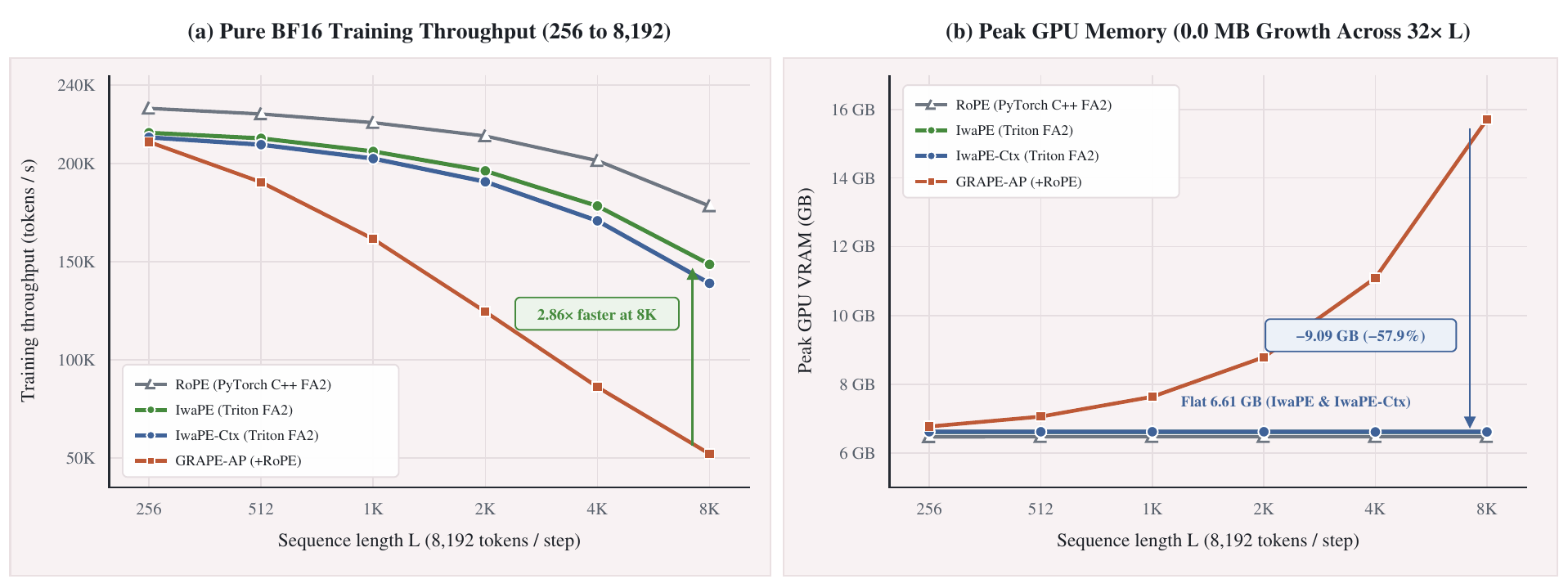}
  \caption{\textbf{Systems scaling on an RTX~4090 with BF16 mixed precision from $L = 256$ to $L = 8{,}192$ ($8{,}192$ tokens/step, compiled).}
  \textbf{(a)} \IwaPE{} retains $83.3\%$ of native C++ FlashAttention-2 RoPE throughput at $8\text{K}$ and runs $2.86\times$ faster than explicit-bias GRAPE-AP (+RoPE).
  \textbf{(b)} \IwaPE{} and \IwaPE{}-Ctx stay flat at $6.61\text{ GB}$ across a $32\times$ length increase, saving $9.09\text{ GB}$ ($57.9\%$) at $8\text{K}$.}
  \label{fig:triton-systems}
\end{figure}

We next benchmark training throughput and peak VRAM under BF16 mixed precision across $L = 256$ to $8{,}192$ at fixed $8{,}192$ tokens/step on a $30\text{M}$-parameter Transformer ($6$ layers, $6$ heads, $d_{\text{model}} = 384$) on RTX~4090 (\cref{tab:systems,fig:triton-systems}).

\begin{table}[t]
\centering
\caption{\textbf{Systems scaling on an RTX~4090 with BF16 mixed precision ($L = 256 \to 8{,}192$, fixed $8{,}192$ tokens/step, compiled).} \IwaPE{} and \IwaPE{}-Ctx maintain flat $6.61\text{ GB}$ peak VRAM across a $32\times$ length increase while running up to $2.86\times$ faster than explicit-bias GRAPE-AP (+RoPE) at $8\text{K}$.}
\label{tab:systems}
\footnotesize
\setlength{\tabcolsep}{3.6pt}
\fitlinewidth{%
\begin{tabular}{@{}lccccccccc@{}}
\toprule
& \multicolumn{6}{c}{\textbf{Training Throughput (K tok/s)}$\uparrow$} & \multicolumn{2}{c}{\textbf{Peak VRAM (GB)}$\downarrow$} & \textbf{BF16 KV@8K} \\
\cmidrule(lr){2-7}\cmidrule(lr){8-9}
\textbf{Model ($30\text{M}$, Compiled BF16)} & \textbf{256} & \textbf{512} & \textbf{1K} & \textbf{2K} & \textbf{4K} & \textbf{8K} & \textbf{256} & \textbf{8K} & \textbf{(MB)} \\
\midrule
RoPE (PyTorch C++ FA2) & 228.0 & 225.1 & 220.7 & 213.9 & 201.4 & 178.2 & 6.47 & 6.47 (+0.00) & 72.0 \\
GRAPE-AP (+RoPE, $p{=}8$) & 210.9 & 190.4 & 161.4 & 124.4 & 86.0 & 52.0 & 6.77 & 15.70 (+8.93) & 76.5 \\
\midrule
\textbf{\IwaPE{} (Triton FA2)} & 215.6 & 212.7 & 206.1 & 196.1 & 178.2 & \textbf{148.5} & \textbf{6.61} & \textbf{6.61 (+0.00)} & \textbf{72.0} \\
\textbf{\IwaPE{}-Ctx (Triton FA2)} & 213.2 & 209.5 & 202.4 & 190.6 & 170.7 & 138.8 & 6.62 & \textbf{6.61 (+0.00)} & 73.1 \\
\bottomrule
\end{tabular}%
}
\end{table}

Across $L = 256$ to $8{,}192$, \IwaPE{} exhibits zero measurable VRAM growth ($6.61\text{ GB}$ flat) and retains $83.3\%$ of native C++ FlashAttention-2 RoPE throughput at $8\text{K}$, whereas explicit-bias path-integral attention climbs to $15.70\text{ GB}$ and runs $2.86\times$ slower.

\paragraph{Summary of WikiText-103 and controlled ablations.}
To verify cross-dataset consistency and test each theoretical prediction, we ran controlled $30\text{M}$ WikiText-103~\citep{merity2017wikitext} experiments on the same RTX~4090 setup.
At $L_{\text{train}} = 2{,}048$ ($10\text{K}$ steps, BF16 mixed precision), \IwaPE{}-Ctx and \IwaPE{} again finish first and second across $2\text{K}$, $4\text{K}$, and $8\text{K}$, lowering $8\text{K}$ perplexity to $44.59$ and $44.93$ vs.\ $48.06$ for official GRAPE-AP and $54.12$ for RoPE.
In single-variable ablations ($L = 256 \to 1{,}024$), smooth parameterization via $\rho = \tanh(\alpha)$ traps all $288/288$ parabolic blocks near $\rho \approx 0.99$ and raises $4\times$ perplexity by $9.3\times$ (from $184.66$ to $1{,}715.76$), directly confirming \cref{thm:bounce}.
Disabling softplus sign gating degrades in-distribution perplexity by $61.3$ points, while raw symplectic scoring ($\omega$) and contragredient Euclidean scoring (\cref{thm:unified}) converge within $0.0015$ validation loss.
Finally, in a $5\text{K}$-step $L = 1{,}024 \to 4{,}096$ diagnostic run, replacing global BF16 shearing and finite clamp buffers with two-phase locking and tile-relative Triton BF16 drops $4\times$ perplexity from $74.39$ to $44.79$, matching FP32 two-phase execution to two decimal places.

\section{Discussion and Limitations}
\label{sec:limitations}

\paragraph{Relationship to RoPE with a content-dependent bias.}
Under two-phase locking, the attention score of \IwaPE{} in \eqref{eq:triton-score} can be written directly as partial RoPE plus a Euclidean content inner product and a content-dependent distance bias:
\begin{eqbox}
\begin{equation}
  s_{m,n} = \frac{1}{\sqrt{d}}\Big(
    \underbrace{\tilde{\bq}_{m,\mathrm{rot}}^\top \tilde{\bk}_{n,\mathrm{rot}}}_{\text{rotary attention}}
    + \underbrace{\hat{\bq}_{m,\mathrm{cone}}^\top \hat{\bk}_{n,\mathrm{cone}}}_{\text{content attention}}
    - \underbrace{(\tau_m - \tau_n)\,\bu_m^\top \bw_n}_{\text{content-dependent distance bias}}
  \Big).
\end{equation}
\end{eqbox}
This algebraic equivalence is an advantage of the final operator: it runs on standard attention primitives without computing matrix exponentials during training.
At the same time, the Iwasawa framework provides a systematic way to derive the structure of this bias, analyze continuous alternatives, and identify when they fail.
Specifically, \cref{cor:nilpotent} shows why a $2\times 2$ nilpotent generator yields $\bq^\top\bk - (m-n)(\betaa^\top\bq)(\bxi^\top\bk)$ so that the same coordinates serve both content similarity and orthogonal rank-$1$ gating without extra probe dimensions; \cref{thm:bounce} explains why continuous interpolation between rotations and shears flips sign past $L^* = \pi/(\theta\sqrt{1-\rho^2})$; and \cref{prop:tile-reset} allows evaluating the operator accurately in BF16 inside FlashAttention-2 tiles.

\paragraph{Limitations and future work.}
First, our pretraining experiments are limited by single-GPU compute ($24\text{ GB}$ RTX~4090) to $124\text{M}$ parameters, $1.0\text{B}$ tokens, and contexts up to $16\text{K}$; scaling to larger models, longer token budgets, and sweeping $f_{\mathrm{shear}}$ across head dimensions and ultra-long contexts remain for future work.
Second, the marginal language-modeling gain of \IwaPE{}-Ctx over static \IwaPE{} at $124\text{M} \times 1.0\text{B}$ is modest ($3.2722$ vs.\ $3.2753$), and decreasing long-context perplexity alone does not establish selective long-range retrieval, which requires direct passkey and needle-in-a-haystack tests.
Third, pushing \IwaPE{}-Ctx toward $1\text{M}$-token sequences would benefit from storing $\Phi_h(m)$ in \texttt{float64}, and unrolling $K_c = 4$ unipotent channels directly in CUTLASS/CUDA FlashAttention-3 is a straightforward engineering step.
Finally, incorporating bounded versions of the hyperbolic factor $A$ and extending \IwaPE{} to multi-dimensional domains (where distinct axis generators must commute to retain relative-position equivariance) are promising directions.

\section{Conclusion}
\label{sec:conclusion}

We introduced \textbf{\IwaPE{}}, a positional encoding framework organized by the Iwasawa decomposition $\Sp(2,\R) = KAN$ acting directly on $\R^d$.
Volume preservation with zero Lyapunov exponents isolates the closed causal light cone $\Delta \ge 0$, nilpotent generators in $N$ produce rank-$1$ orthogonal bilinear distance gating inside the original head coordinates, and Conjugacy Collapse together with Elliptic Bounce motivate locking each head to rotary ($K$) and unipotent ($N$) blocks.
Paired with a fused Triton tile-relative FlashAttention-2 kernel, \IwaPE{} and \IwaPE{}-Ctx outperform RoPE, FoX, and official GRAPE-AP across $124\text{M}$ FineWeb-Edu pretraining, monotonic $8\times$ extrapolation to $16\text{K}$, and seven zero-shot benchmarks while preserving RoPE-class memory and nearly double the training speed of GRAPE-AP.

\bibliographystyle{plainnat}
\bibliography{references_arxiv}

\end{document}